# A Minimal Action-Conditioned Energy-Based Predictive Model Learns a Filtering-Sufficient Latent State from a Single Scalar Observation

**Selçuk Yazar**[1*]
[1] Department of Software Engineering, Faculty of Engineering, Kırklareli University
Kırklareli, Türkiye
selcukyazar@klu.edu.tr

## *Abstract*

Can a small learned model that receives one scalar light reading per step build a latent state good enough for multi-step prediction and planning when most locations produce the same reading? We study a minimal action-conditioned energy-based predictive model. It keeps a low-dimensional latent state, advances it with an action-gated transition, scores the next reading with an energy normalised exactly by one-dimensional quadrature, and corrects the state after each reading with a few analytic prediction-error steps. It is trained only to maximise the likelihood of future readings over a ten-step horizon. On an aliased ring of 24 positions, an exact Bayes filter gives the optimal predictive density and the filtering posterior over positions. With 514 parameters, the model is the smallest that meets pre-registered viability thresholds on all seeds, with planning success of 0.920. With 1,378 parameters, its ten-step predictive Kullback–Leibler divergence from the exact filter is 0.158 nats, against 0.587 or more for window, recurrent and persistence baselines; a probe recovers the filtering posterior from its latent state with a coefficient of determination of 0.914; and planning in the latent state succeeds in 0.882 of episodes, against 0.135 for a reactive hill-climbing controller. One prediction-error step, action conditioning and at least eight latent dimensions are each necessary. A twenty percent change of sensor gain collapses planning, but maximum-likelihood selection over a bank of 21 fixed-gain copies of the filter restores success to between 0.76 and 0.89 without retraining. Exact normalisation keeps the energy-based model cheap and testable.

# 1. Introduction

An agent that cannot see its state must act on a summary of its history. In partially observable Markov decision processes (POMDPs), the filtering posterior over hidden states, called the belief state in that literature, is that summary: it is a sufficient statistic for optimal control [1]. Predictive-state theory gives an operational version: a state is sufficient when it yields the distribution of future observations for any future action sequence [2].

Learned world models approximate such states from rich inputs and plan in them. PlaNet plans with the cross-entropy method over recurrent latent rollouts from pixels [3]. V-JEPA 2 plans by minimising a goal-conditioned energy over action-conditioned latent predictions from video [4]. Both work with high-dimensional observations and large networks.

This paper studies the opposite end of the sensing range: one scalar light reading per step. Single-channel sensing is common in biology. Bacteria steer by comparing one chemical signal over a few seconds [5], and many larvae and algae perform phototaxis with a single eyespot [6].

For a learning agent, a scalar sensor makes perceptual aliasing extreme [7]. Most places produce the same reading, so position can only be inferred from how the reading changes as the agent acts. This is the sensorimotor view of perception [8].

We ask how small a learned predictive function can be while still building a filtering-sufficient state from such a signal, and which of its parts are necessary. A scalar observation gives two practical advantages. First, an energy-based density over a one-dimensional observation can be normalised exactly by quadrature, whereas energy-based models usually need sampling, score matching or noise-contrastive estimation [9].

Second, a small discrete world has an exact Bayes filter that can serve as the reference. Sufficiency can then be measured directly, not only through task success. Task success alone is a weak test, because an agent can behave well with an inaccurate model [10].

Formally, the model is a parametric conditional density estimator with a recursive latent state. At each step it maps the previous latent state, the last action and the new reading to an updated latent state. From that state it gives an exact density over future readings for any action sequence:

$$F_\theta: (h_{t-1},\, a_{t-1},\, o_t) \;\mapsto\; \left(h_t,\; p_\theta(o_{t+k} \mid h_t,\, a_{t:t+k-1})\right), \qquad k = 1,2,\ldots \tag{1}$$

The paper makes four contributions:

1. A minimal action-conditioned energy-based predictive function (EOP). It combines an action-gated transition, a quadrature-normalised energy over the scalar reading and prediction-error state inference. It has $3d^2 + 36d + 34$ parameters and is trained only on the multi-step likelihood of future readings.
2. An evaluation of latent sufficiency against the exact Bayes filter. It covers the predictive Kullback–Leibler (KL) divergence from the exact predictive density up to 30 steps, posterior-decoding probes, counterfactual action tests, and planning against exact-posterior and true-state planners.
3. A minimum viable model. With $d = 8$ (514 parameters), the function meets pre-registered prediction, planning and non-collapse thresholds on all seeds.
4. Ablations that identify the necessary components, a robustness profile, and a comparison with the reported results of the closest prior studies.

## 2. Aim and Significance of the Study

The aim is to establish whether a minimal action-conditioned energy-based predictive function, receiving only one scalar light reading per step, can learn a latent state sufficient for multi-step prediction and planning in an aliased environment, and how small that function can be. Four research questions follow from this aim.

- **RQ1, sufficiency.** How close are the function's predictive densities and latent state to the exact Bayes filter?
- **RQ2, utility.** Does planning in the learned latent outperform reactive control and approach planners that use the exact filtering posterior?
- **RQ3, minimality.** What is the smallest parameter count that meets thresholds fixed before the experiments?
- **RQ4, necessity and robustness.** Which components are required, and how does performance change with observation noise, actuator slip, light gain and missing readings?

The study matters in four ways.

1. **A concrete size bound.** It shows that a few hundred learned parameters can build a filtering-sufficient state from one scalar light sensor. This is relevant for single-pixel and low-power robots, and for models of minimal cognition, where internal state is usually hand-designed or evolved rather than learned [11].
2. **A clean measurement.** The exact Bayes filter separates three properties that are usually conflated: prediction accuracy, latent sufficiency and planning success.
3. **A tractable energy-based world model.** Exact normalisation turns the energy model into a likelihood model with exact KL divergences. Large energy-based and joint-embedding world models do not have this property.
4. **A learned prediction-error update.** State inference is an explicit prediction-error correction, as in predictive coding [12]. Because its step size is learned, one correction step per reading is enough. A hand-specified free-energy agent with one binary sensor used tens to hundreds of gradient iterations per time step [13].

## 3. Literature Review

### 3.1 Sufficient States and Predictive Representations

The filtering posterior is the sufficient statistic of history for control in a POMDP [1]. Predictive state representations define state by action-conditional predictions of future observations and can be learned from data [2]. The minimal sufficient statistic for prediction is the causal state [14].

Approximate-information-state theory shows that a recursively updated summary that predicts the next observation and reward well supports planning with bounded loss [15]. Self-predictive objectives, which predict future latents instead of observations, fit the same frame [16]. Together these results make the multi-step, action-conditioned predictive density the correct target for a sufficiency test.

### 3.2 Learned Latents that Approximate Filtering Posteriors

Recurrent networks trained for control or prediction can acquire information about the filtering posterior. Their hidden states gain mutual information with the exact posterior during Q-learning, and return rises with that information [17]. GRUs trained only on value develop linearly decodable posteriors, but only above a capacity threshold [18].

Meta-trained recurrent agents behave like Bayes-optimal agents and can be simulated by them [19]. Adding predictive modules brings meta-RL representations closer still to the Bayes-optimal agent [20]. Next-token predictors encode the geometry of hidden-Markov filtering posteriors linearly [21].

Decoding accuracy alone can overstate what a representation holds. Probes therefore need control conditions [22]; we use an untrained function as that control. Plain recurrent networks are strong baselines in POMDPs [23], so we include a GRU [24].

### 3.3 Energy-Based and Latent World Models

Latent world models plan by rolling out learned dynamics and optimising action sequences, often with the cross-entropy method [3, 25]. Joint-embedding predictive architectures predict in latent space instead of observation space [26], and V-JEPA 2 plans with them from video [4].

Energy-based dynamics models also support planning directly [27]. Energy-based densities over a continuous scalar target exist for regression, but they are normalised by sampling [28]. None of these studies compares its latent with an exact filtering posterior. Exact quadrature normalisation over a one-dimensional observation is the simplification that our setting allows.

Joint-embedding world models must also be guarded against representation collapse, usually by a regulariser on the distribution of the embedding. Sun et al. [29] show that a batch-normalised projector removes a component shared across inputs, so a regulariser placed after it cannot restore variation that the encoder has lost. Their supply-and-demand loss (SADL) adds a one-sided constraint on the encoder. It lowered the collapse rate over ten seeds from 50% to 0%, and raised four-task LeWorldModel success after one epoch from 32.0% to 65.0%. Likelihood-trained models such as ours do not face this failure, because a state that ignores the observation cannot lower the loss.

### 3.4 Predictive Coding and Active Inference

Prediction-error minimisation as a mechanism of inference goes back to predictive coding [12] and the free-energy principle [30]. Refining an amortised guess with a few iterative steps narrows the amortisation gap [31].

Tani's work coupled learned recurrent forward models with planning, first from range sensing [32] and later with predictive-coding inference of latents [33]. Active-inference phototaxis can succeed with a generative model that does not predict accurately [10]. This is why we score planning and sufficiency separately.

### 3.5 Minimal Sensing

Minimal-cognition research studies evolved agents with few sensors as dynamical systems, without posterior-based metrics [11]. Temporal-difference networks learn action-conditional predictions from a single observation bit but stop at prediction [34]. Agents with a few one-pixel light sensors solve navigation and control with model-free policies [35].

### 3.6 Reported Results of the Closest Studies

The closest studies use different worlds and metrics, so their numbers cannot be ranked against ours. **Table 1** sets each reported result beside the nearest measure from this study (Section 5).

**Table 1.** Reported results of the closest prior studies beside the nearest measure from this study.

| Study | Sensing and world | Model and inference | How the state was tested | Reported result | Nearest result here (EOP) |
|---|---|---|---|---|---|
| Sutton and Tanner [34] | One observation bit; 7-state random walk; 2 actions | Learned TD network, up to 30 action-conditional predictions | RMSE against true predictions; no planning | One-bit task: errors approached zero; no final value reported | Noisy scalar, 24 positions, slip: 10-step MAE 0.069 vs 0.062 for the Bayes filter; planning 0.882 |
| McGregor et al. [13] | One binary sensor; 16-state ring; moves succeed with $p = 0.75$ | Given generative model; 20–200 free-energy gradient iterations per step | Visual comparison with the exact posterior | Fewer iterations gave blurred, more uncertain posteriors; no numeric error reported | Learned model; one learned correction step: posterior $R^2$ 0.929; no correction: $R^2 \approx 0$ |
| Hennig et al. [18] | Odour and reward cues; 25 hidden states | GRU (2–100 units) trained by TD on value | Linear readout of the filtering posterior ($R^2$) | 50 units: $R^2$ 0.61 and 0.67 after training vs 0.38 and 0.41 untrained; 2-unit networks encode less of it | $d = 16$: softmax-readout $R^2$ 0.914 (MLP) and 0.879 (linear) vs 0.285 and 0.180 untrained; $d \leq 4$ fails |
| Lambrechts et al. [17] | T-maze ($L = 50$, 100) and Mountain Hike | LSTM, GRU, BRC, nBRC, MGU trained by recurrent Q-learning | Mutual information with the exact filtering posterior (MINE) | Optimal policies reach about 6.5 of 6.67 bits ($L = 50$); MI–return correlation 0.53–0.82 | Posterior $R^2$ and planning success rise together with d: 0.239 → 0.959 and 0.04 → 0.91 |
| Kuo et al. [20] | Bandits, Tiger POMDPs, latent-goal cart | Meta-RL RNN with a predictive VAE module; model-free policy | State-machine simulation against the Bayes-optimal agent | Predictive modules gave the closest match; zero-shot dynamic-Tiger return −15.94 vs −25.56 for $RL^2$ | Predictive training alone yields a posterior-encoding latent; plans with its own model |
| Atanov et al. [35] | A few 1×1 photoreceptors; 3-D navigation, continuous control | PPO-trained Transformer policy; no world model | Task success only | 32 photoreceptors matched a camera on target navigation (0.36–0.41 vs 0.12 blind) | One scalar sensor: 0.882 success vs 0.135 reactive and 0.028 random |

Two patterns recur across these studies and ours. Posterior information appears only above a minimum capacity, and it tracks control quality. What this study adds is the learned generative model, the exact predictive-density test and planning in the learned latent, all from one scalar reading.

# 4. Materials and Methods

## 4.1 Environment: an Aliased Ring with One Scalar Light Sensor

The world is a ring of 24 positions. The agent chooses left, stay or right; with probability 0.05 an action fails and the agent stays (slip). The only observation is one light reading, $o_t = \mu(x_t) + \varepsilon_t$ with $\varepsilon_t \sim N(0, \sigma^2)$ and $\sigma = 0.05$.

The light profile $\mu(x)$ is a base level of 0.1 plus two Gaussian bumps in ring distance. The global maximum of 1.0 is at $x = 0$ (width 3.5) and a local maximum of 0.6 is at $x = 10$ (width 1.5). Positions $x$ and $24 - x$ give identical readings, and 92% of positions share their intensity (within $2\sigma$) with at least three others.

Because the world is small and discrete, an exact Bayes filter (the forward recursion of the hidden Markov model) computes the filtering posterior $b_t(x) = p(x_t = x \mid o_{1:t}, a_{1:t-1})$ over the 24 positions and the exact k-step predictive density of future readings. It is the reference for every sufficiency measure. Training data come from a sticky random behaviour policy that repeats its previous action with probability 0.8, from uniformly random starts.

## 4.2 The Minimal Predictive Energy Function

The function keeps a latent state $h_t \in \mathbb{R}^d$ and applies three operations at each step (**Fig. 1**).

1. **Action-gated prior.** One $d \times d$ matrix and one bias per action move the previous state.
2. **Energy over the next reading.** A linear read-out of the state weights 32 fixed Gaussian radial basis features of the reading. The resulting density is normalised exactly on a one-dimensional grid.
3. **Prediction-error correction.** After each reading, K gradient steps on a local free energy pull the state toward values that explain the reading while staying near the prior.

In energy-based terms, $E_\theta(o \mid h)$ is a compatibility energy between the latent state and a candidate reading, $Z(h)$ is its partition function, and the correction is iterative inference that minimises a variational free energy. A joint-embedding predictive architecture (JEPA) defines its predictor and energy in a learned embedding space; here the action-gated transition plays the role of the predictor, but the energy is defined on the observation itself, so the partition function is a one-dimensional integral.

$$\bar{h}_t = \tanh\left(A_{a_{t-1}} h_{t-1} + c_{a_{t-1}}\right), \qquad \bar{h}_0 = h_{\text{init}} \tag{2}$$

$$E_\theta(o \mid h) = -(Wh + b)^\top \varphi(o), \qquad \varphi_m(o) = \exp(-(o - \mu_m)^2/2s^2),\ m = 1, \ldots, 32 \tag{3}$$

$$p_\theta(o \mid h) = \frac{\exp(-E_\theta(o|h))}{Z(h)}, \qquad Z(h) \approx \sum_{g=1}^{200} w_g \exp\left(-E_\theta(o_g \mid h)\right) \tag{4}$$

$$\mathcal{F}_t(h) = -\log p_\theta(o_t \mid h) + \lambda/2 \ \| h - \bar{h}_t \|^2 \tag{5}$$

$$h \leftarrow h + \eta\left[W^\top\left(\varphi(o_t) - \mathbb{E}_{p_\theta(\cdot|h)}[\varphi(o)]\right) - \lambda\left(h - \bar{h}_t\right)\right], \quad K \text{ steps from } h = \bar{h}_t \tag{6}$$

The RBF centres $\mu_m$ are evenly spaced on [−0.3, 1.3] with width $s$ equal to their spacing (0.0516). The quadrature uses the trapezoid rule on 200 grid points. The update is exact gradient descent on $F_t$, because the gradient of $-\log p_\theta(o|h)$ with respect to $h$ is $-W^T(\varphi(o) - E[\varphi])$. The bracketed term is therefore a prediction error in feature space, weighted back onto the state.

The step size $\eta$ and the prior precision $\lambda$ are learned through a softplus (initial values 0.5 and 1.0). The default is $K = 3$; $K = 0$ removes the correction. When a reading is missing, the correction is skipped and $h_t$ equals the prior.

To predict k steps ahead, the state is rolled forward with the prior transition alone, using the planned actions. The predictive density at each step is $p_\theta(o \mid \hat{h}_{t+k})$. It can be multimodal, because the energy is a weighted sum of 32 features.

The learnable parameters are $A_a$ and $c_a$ for three actions, $W$ and $b$, the initial state and the two scalars $\eta$ and $\lambda$:

$$|\theta| = 3(d^2 + d) + (32d + 32) + d + 2 = 3d^2 + 36d + 34 \tag{7}$$

This gives 118, 226, 514, 1,378 and 4,258 parameters for $d$ = 2, 4, 8, 16 and 32.

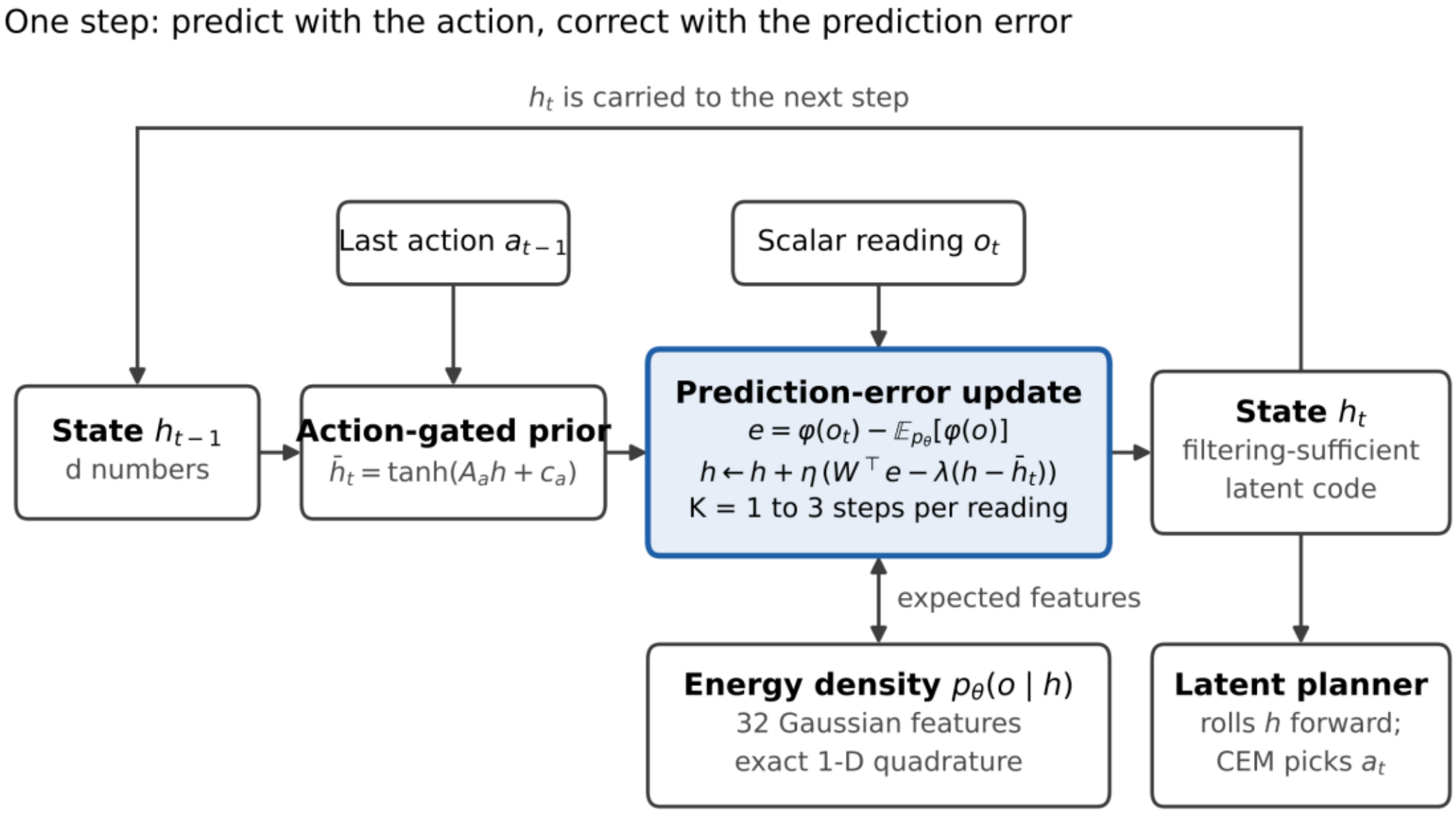

**Fig. 1.** One step of the function. The last action selects the prior transition. The reading's prediction error, computed with the exactly normalised energy density, corrects the state. The new state is carried to the next step, and the planner rolls it forward under candidate action sequences.

## 4.3 Training Objective

The function is trained only to predict readings. From every filtered state $h_t$, the latent is rolled open-loop through the true future actions for $H = 10$ steps, and the loss averages the negative log-likelihood of each future reading. A one-step term scores each reading under its own prior.

$$\mathcal{L}(\theta) = \frac{1}{|\mathcal{I}|} \sum_{(t,k)\in\mathcal{I}} -\log p_\theta\left(o_{t+k} \mid \hat{h}_{t+k}\right) + \frac{1}{T} \sum_t -\log p_\theta\left(o_t \mid \bar{h}_t\right), \qquad k = 1, \ldots, H \quad (8)$$

Each Adam update draws 64 fresh sequences of 64 steps. The learning rate is $3 \times 10^{-3}$ with cosine decay to 10%, and gradient norms are clipped at 1.0. Runs use 1,500 updates, and 4,000 updates in the training-length check. No variance floor or other anti-collapse term is needed: a state that ignores the light cannot lower the likelihood.

## 4.4 Planning in the Learned Latent

The agent plans by receding-horizon cross-entropy search over action sequences [25]. The objective is the sum of predicted mean readings over a 15-step horizon. The search uses a population of 128, 16 elites and 4 iterations, with sticky proposals, kept elites and warm starts in the style of iCEM [36]. It re-plans at every step.

Two tasks are used.

- **Standard task.** From a random start, reach $x = 0$ and stay there for 5 consecutive steps within 60 steps. The local maximum at $x = 10$ traps a greedy hill-climbing controller.
- **Darkness task.** Readings are missing at steps 8–39 of a 40-step episode. The agent must reach and hold $x = 0$ for 5 steps during the darkness, using its latent alone.

Five reference controllers face the same starts, slips and noise. These are random actions, a reactive hill-climbing controller, and an open-loop planner on the exact filtering posterior. A posterior-sampling planner draws a state from the exact posterior each step and plans as if it were true. A true-state planner has full observability.

## 4.5 Baselines and Ablations

The baselines are persistence and an 8-step window model with the same transition and energy head. A GRU with a matched parameter count is trained on squared error and given a Gaussian predictive density. Variants of the function remove action conditioning (one shared transition) or the correction ($K = 0$). An untrained function serves as the probe control.

Ablations vary the latent size $d \in \{1, 2, 4, 8, 16, 32\}$, the number of correction steps $K \in \{0, 1, 3, 5\}$, the training horizon $H \in \{1, 5, 10, 15\}$ and the observation noise $\sigma \in \{0, 0.01, 0.05, 0.1, 0.2\}$. A gated amortised update was tested in place of the gradient steps. Test-time shifts raise the slip to 0.15 or scale the whole light profile by 0.8 or 1.2.

## 4.6 Evaluation Protocol

**Prediction.** On a fixed test set of 512 trajectories of 100 steps, predictions are made from origins $t = 20$–$69$ for horizons $k = 1$–$30$, using the true future actions. We report $KL(p_{Bayes} \| p_\theta)$ in nats, computed by quadrature, and the absolute error of the predicted mean reading (MAE).

**Latent sufficiency.** Probes map $h_t$ to the exact 24-state filtering posterior with soft targets. They are a linear softmax map and an MLP with one hidden layer of 64 units, trained on 70% of trajectories and tested on the other 30%. We report $R^2$ against the exact posterior and true-position accuracy.

**Counterfactual prediction.** At 10 origins per test trajectory, the simulator state is cloned and each action is applied 8 times. Distinctness is the correlation between the predicted and true action-centred outcomes after 5 steps.

**Observation dependence.** An observation-blindness $R^2$ compares the latent computed from real readings with the latent computed from a constant reading. A value near 1 means the latent ignores the light.

**Thresholds fixed before the experiments.** A minimum viable model needs standard-task success of at least 0.80 over 200 episodes per seed, a 10-step MAE of at most 0.10 and a latent standard deviation of at least 0.05. The smallest viable parameter count is called $M^*$. Stricter sufficiency criteria were also set: 10-step KL below 0.05 nats, posterior $R^2$ above 0.9, and success within 0.10 of the best exact-posterior planner.

**Statistics.** The main comparison uses 5 seeds; capacity, ablation and robustness runs use 3. We report seed means with 95% t-intervals and paired t-tests over seeds, with Holm correction within pre-specified families. All runs used our simulation and training code (version 2.1) on CPU with PyTorch.

## 4.7 Test-Time Gain Inference

A gain change multiplies every reading, $o_t = g \cdot \mu(x_t) + \varepsilon_t$, while the trained function has only seen $g = 1$. To test whether it can recover without retraining, $g$ is inferred during each episode. Every weight and the planner stay as trained. Three variants are compared.

- **Known gain (upper bound).** Each reading is divided by the true $g$ before the prediction-error correction.
- **Online log-gain gradient.** $\gamma = \log g$ is a slow scalar state per episode, starting at 0. Before each correction, $\gamma$ takes one gradient step on the predictive log-density of the reading under the prior latent (below). The step size is 0.005, the gradient is clipped to $\pm 5$ and $\gamma$ stays in $[\log 0.5, \log 2]$. The latent is then corrected with $o_t \cdot e^{-\gamma}$.
- **Gain bank.** $K = 21$ copies of the filter run side by side, each with a fixed gain $g_k$ on a

logarithmic grid from 0.6 to 1.6. Each copy sums the exact log-density of its own readings. The planner uses the latent of the copy with the largest sum, the maximum a posteriori gain under a flat prior on the grid.

$$\log p(o_t \mid h_t^0, g) = \log p_\theta(o_t/g \mid h_t^0) - \log g \tag{9}$$

$$L_{k,t} = \sum_{s \le t} \log p\left(o_s \mid h_{k,s}^0, g_k\right) \tag{10}$$

$$\hat{g}_t = g_{\underset{k}{\operatorname{argmax}} L_{k,t}} \tag{11}$$

The step size and the 21-point grid were fixed before any planning run, from filter-only checks under random actions on episodes not used for evaluation. A 41-point grid from 0.6 to 1/0.6, which contains $g = 1$, was added after the first results showed a cost at the training gain; it is reported as post hoc. The bank adds no parameters. Its filtering costs K times that of one filter, but planning dominates the run time.

The tests use the $\sigma = 0.05$ models of the robustness runs ($d = 16$) and of the capacity runs ($d = 8$), 3 seeds each, on the standard task with 200 episodes. Environment and planner seeds match the uncorrected runs, so every comparison uses common random numbers. Without correction, the wrapper reproduces the original run episode by episode.

# 5. Experiments and Results

The function learns a filtering-sufficient latent state from one scalar reading. At $d = 16$ its predictions are far closer to the Bayes filter than every baseline, the exact filtering posterior can be decoded from its latent with $R^2 = 0.914$, and planning in its latent succeeds in 0.882 of episodes. The smallest viable version has $d = 8$ and 514 parameters.

## 5.1 Multi-Step Prediction Close to the Bayes Filter (RQ1)

**Table 2** compares open-loop predictions with the exact Bayes predictive density. The function's 10-step KL is 0.158 nats, against 0.587 for the window model, 0.712 for the GRU and 1.515 for persistence. All five baseline differences are significant (paired t-test, Holm-adjusted $p \le 1 \times 10^{-5}$). Its 10-step MAE of 0.069 is close to the Bayes filter's 0.062.

**Table 2.** Prediction and latent sufficiency on the ring ($d = 16$, 1,500 updates, 5 seeds; 95% t-intervals for EOP). KL is $KL(p_{Bayes} \parallel p_{model})$ in nats; the GRU is parameter-matched.

| Model | KL, $k = 1$ | KL, $k = 10$ | KL, $k = 30$ | MAE, $k = 10$ | Posterior $R^2$ (MLP probe) | Position accuracy |
| --- | --- | --- | --- | --- | --- | --- |
| **EOP, gradient correction** | 0.140 [0.132, 0.147] | **0.158** [0.140, 0.176] | 0.372 [0.324, 0.421] | 0.069 | **0.914** [0.898, 0.930] | 0.881 |
| EOP, amortised correction | 0.102 | 0.154 | 0.605 | 0.071 | 0.939 | 0.898 |
| 8-step window model | 0.265 | 0.587 | 1.180 | 0.125 | 0.651 | 0.693 |
| GRU, squared error | 0.398 | 0.712 | 0.891 | 0.114 | 0.782 | 0.800 |
| EOP without actions | 0.514 | 1.174 | 0.922 | 0.229 | 0.351 | 0.439 |
| EOP without correction ($K = 0$) | 1.458 | 1.193 | 0.903 | 0.234 | −0.001 | 0.042 |
| Persistence | 0.708 | 1.515 | 1.284 | 0.277 | 0.221 | 0.300 |
| Untrained EOP (probe control, 3 seeds) | — | — | — | — | 0.285 | 0.418 |
| *Exact Bayes filter (reference)* | 0 | 0 | 0 | 0.062 | 1 | 0.933 (MAP) |

The GRU's single Gaussian cannot represent the multimodal predictions that aliasing produces; its KL is already 0.398 at $k = 1$. The amortised variant fits the next reading better (KL 0.102 at $k = 1$, Holm $p = 0.0014$) but drifts faster over 30 steps.

The remaining gap to the exact filter lies in the latent dynamics, not in the density head. Fitting the head's 32 weights directly to the exact predictive densities, with no latent, reaches a mean KL of at most 0.0001 nats. The gap shrinks with capacity and training: 10-step KL falls from 0.151 ($d = 16$, 1,500 updates) to 0.105 (4,000 updates) and 0.073 ($d = 32$, 4,000 updates). No tested budget reached the stricter pre-registered criterion of 0.05 nats.

## 5.2 A Latent State that Encodes the Filtering Posterior (RQ1)

An MLP probe recovers the exact filtering posterior from the 16-dimensional latent with $R^2 = 0.914$, and a linear softmax probe with $R^2 = 0.879$. The untrained function gives 0.285, so the posterior code is learned, not an artefact of the probe. Position accuracy is 0.881, against 0.933 for the exact filter's maximum a posteriori estimate.

The latent also localises quickly. The probe reaches 80% position accuracy 8 steps after a reset, against 5 steps for the Bayes filter and 27 for the GRU; the window model never reaches it. The latent depends on the light: its observation-blindness $R^2$ is negative ($-0.55$ at $d = 16$), so a constant reading changes it more than its own variance.

The function predicts the consequences of actions it did not take. In cloned-state tests, the correlation between predicted and true action-dependent outcomes after 5 steps is 0.979 at $d = 16$ and 0.948 at $d = 8$, against 0.994 for the Bayes filter.

## 5.3 Planning in the Learned Latent (RQ2)

Planning in the latent succeeds in 0.882 of standard-task episodes, 0.747 above the reactive hill-climbing controller (Holm $p = 9.5 \times 10^{-5}$). It trails the posterior-sampling planner by 0.113 and the true-state planner by 0.118 (**Table 3**). With 4,000 updates, success rises to 0.943, within 0.10 of the best exact-posterior planner.

**Table 3.** Standard-task planning on the ring (5 seeds, 200 episodes per seed, 60 steps). Learned models use $d = 16$.

| Controller | Information used | Success [95% CI] | Steps to success |
| --- | --- | --- | --- |
| True-state planner | true position | 1.000 | 10.5 |
| Posterior-sampling planner | exact filtering posterior | 0.995 [0.991, 0.999] | 16.2 |
| **EOP latent planner** | **learned latent** | **0.882** [0.794, 0.970] | 20.1 |
| EOP latent planner, amortised correction | learned latent | 0.860 [0.790, 0.930] | 16.2 |
| Open-loop exact-posterior planner | exact filtering posterior | 0.745 [0.693, 0.797] | 14.4 |
| Window-model planner | last 8 readings | 0.716 [0.639, 0.793] | 21.5 |
| GRU planner | learned latent | 0.470 (seeds 0.03–0.98) | 29.7 |
| EOP with latent reset every step | current reading | 0.237 | 27.7 |
| Reactive hill-climbing controller | current reading | 0.135 | 11.6 |
| Random actions | none | 0.028 | 23.2 |
| EOP without actions | learned latent | 0.020 | 11.3 |

The open-loop exact-posterior planner does worse than the learned function because of a planner artefact. On the mirror-symmetric flanks of the brightest peak, staying put yields no information, so it fails to choose a direction and succeeds from only 0.389 of those starts. The function's planner succeeds from 0.855 of them, because its deterministic latent commits to one hypothesis and then corrects it.

In the darkness task, readings are missing for 32 steps. The $d = 8$ function succeeds in 0.555 of episodes, against 0.613 for the open-loop exact-posterior planner (not significant), 0.067 for the reactive hill-climbing controller and 0.017 for random actions.

## 5.4 Minimum Viable Model (RQ3)

The function crosses all three pre-registered thresholds between $d = 4$ (226 parameters) and $d = 8$ (514 parameters), as **Fig. 2** shows. At $d = 8$, every seed passes, with mean success 0.920 [0.802, 1.038] and 10-step MAE 0.083 [0.060, 0.107]. $M^*$ is therefore 514 parameters.

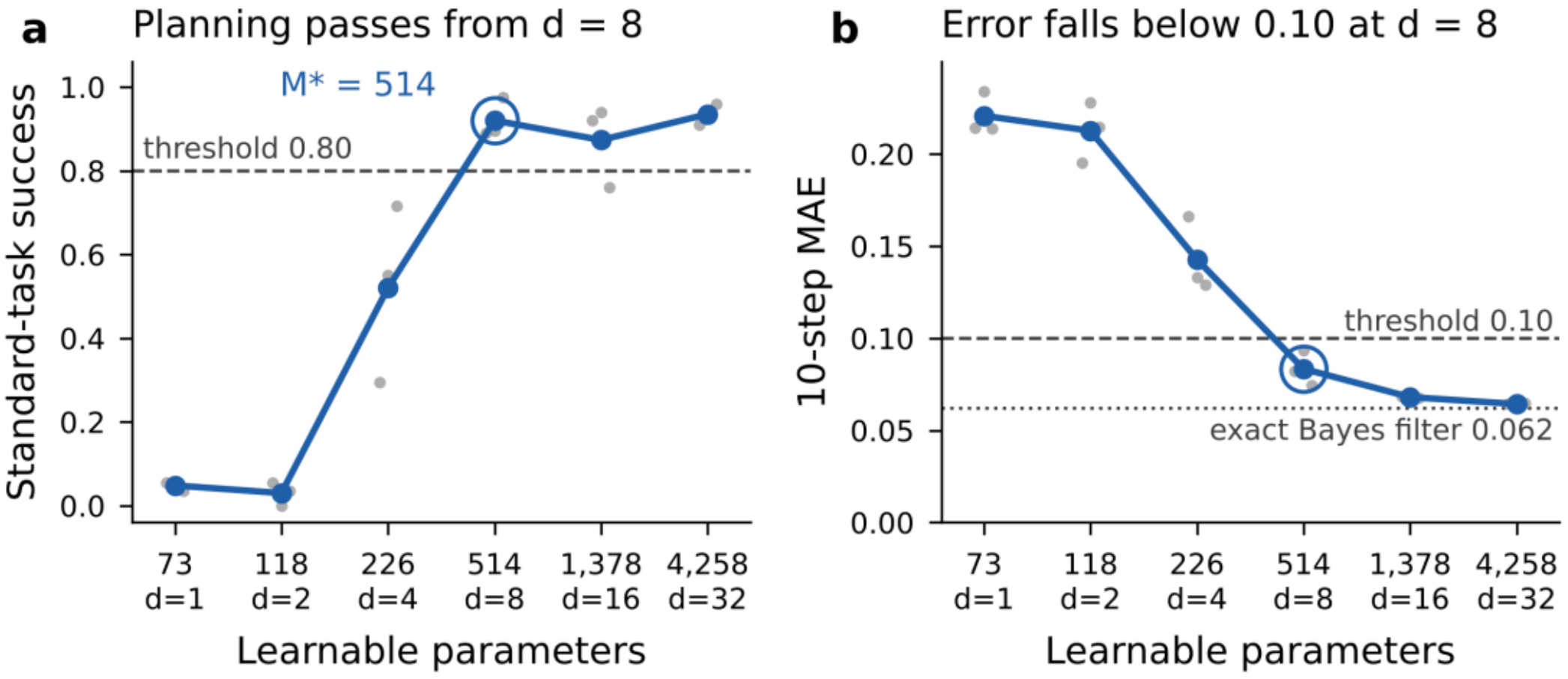

**Fig. 2.** Capacity frontier. (a) Standard-task planning success and (b) 10-step open-loop prediction error against the number of learnable parameters. Dashed lines are the pre-registered thresholds (success $\geq 0.80$, MAE $\leq 0.10$); the dotted line is the Bayes filter's MAE. The ring marks $M^*$, the smallest size at which every seed passes both thresholds.

Posterior $R^2$ follows the same steps: 0.149, 0.239, 0.548, 0.839, 0.918 and 0.959 for $d = 1, 2, 4, 8, 16$ and $32$. Pass counts are not monotone in $d$. At $d = 16$ one seed plans at 0.760 although its MAE is 0.068, so planning varies more across seeds than prediction does.

## 5.5 Which Components Are Necessary (RQ4)

Three components are necessary, and one is a trade-off.

1. **The prediction-error correction.** Without it ($K = 0$), the posterior probe is at chance ($R^2 = -0.001$). One step is enough: $K = 1, 3$ and $5$ do not differ significantly on any metric (**Table 4**). The gated amortised update performs the same on planning ($p = 0.52$).
2. **Action conditioning.** With one shared transition, 10-step KL rises to 1.174 and planning success falls to 0.020 (**Tables 2** and **3**).
3. **Latent size.** Below $d = 8$ neither prediction nor planning is reliable (Section 5.4).
4. **Training horizon, a trade-off.** $H = 1$ gives the best one-step KL but a poor 30-step KL; $H = 15$ gives the best 30-step KL. Planning success does not differ significantly across $H$.

**Table 4.** Ablations of the correction and the training horizon ($d = 16$, 3 seeds; planning over 100 episodes per seed, default over 200).

| Setting | KL, $k = 1$ | KL, $k = 10$ | KL, $k = 30$ | Posterior $R^2$ | Success |
| --- | --- | --- | --- | --- | --- |
| Default ($K = 3$, $H = 10$, 1,500 updates) | 0.137 | 0.151 | 0.348 | 0.918 | 0.873 |
| $K = 1$ | 0.133 | 0.141 | 0.323 | 0.929 | 0.920 |
| $K = 5$ | 0.136 | 0.148 | 0.354 | 0.922 | 0.857 |
| $H = 1$ | 0.099 | 0.346 | 1.010 | 0.900 | 0.947 |
| $H = 5$ | 0.114 | 0.196 | 0.542 | 0.922 | 0.803 |
| $H = 15$ | 0.157 | 0.141 | 0.271 | 0.924 | 0.923 |
| 4,000 updates | 0.097 | 0.105 | 0.330 | 0.949 | 0.943 |
| $d = 32$, 4,000 updates | 0.057 | 0.073 | 0.331 | 0.971 | 0.902 |

## 5.6 Robustness

When training and test share the same observation noise, the function degrades gracefully and tracks the posterior-sampling planner (**Fig. 3**). Posterior decoding degrades first: probe $R^2$ is 0.985, 0.918, 0.847 and 0.696 at $\sigma = 0.01$, 0.05, 0.1 and 0.2.

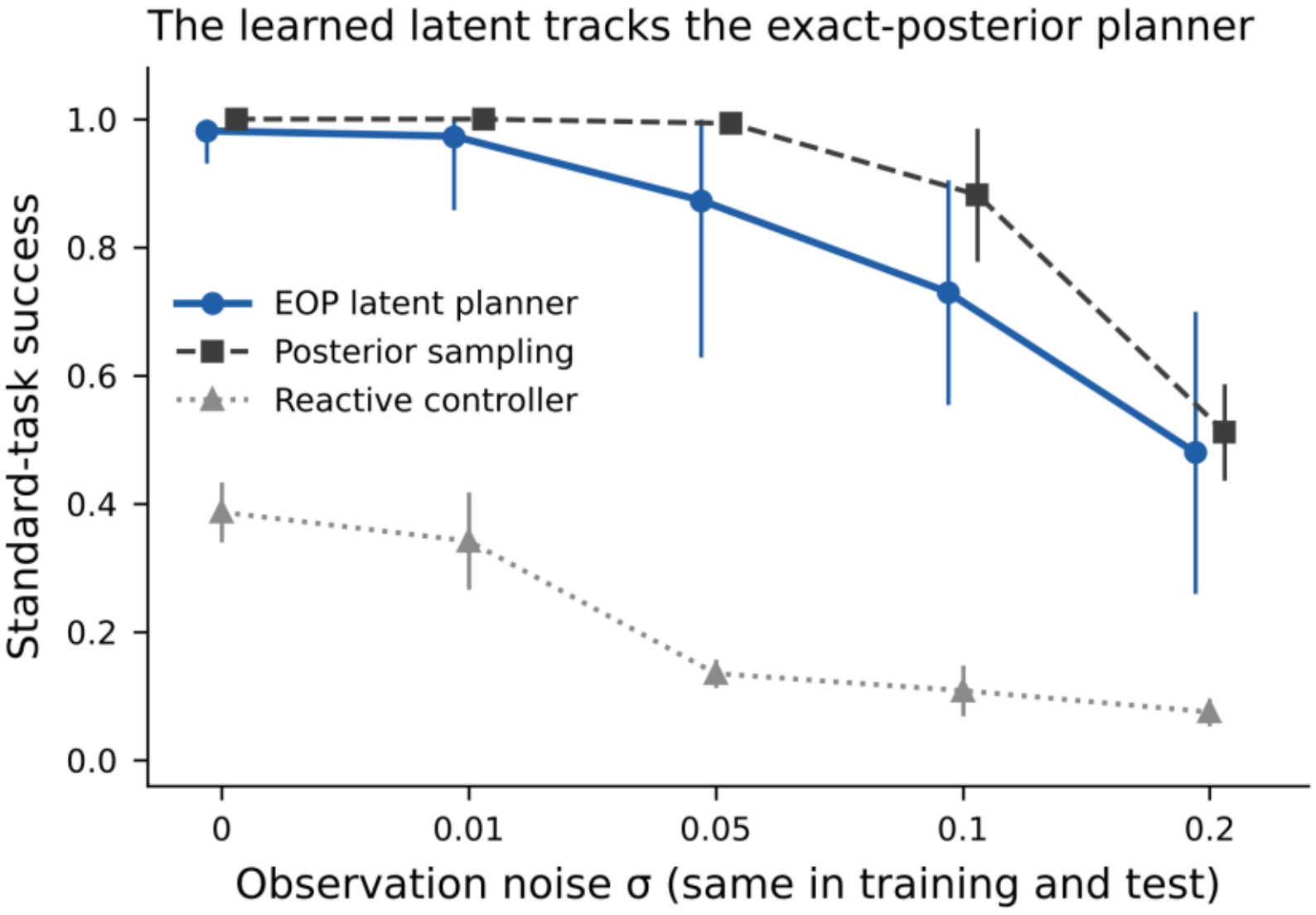

**Fig. 3.** Standard-task success against observation noise, with the same noise in training and test. The function ($d = 16$) is compared with the posterior-sampling planner on the exact filtering posterior and with the reactive hill-climbing controller. Its value at $\sigma = 0.05$ (0.873, 3 seeds) comes from a different set of runs than **Table 3** (0.882, 5 seeds).

The function is robust to a change of actuator slip at test time. Raising slip from 0.05 to 0.15 lowers success from 0.873 to 0.815. It is not robust to a change of light gain. Scaling the whole profile by 0.8 or 1.2 drops success to 0.002 and 0.042, below the reactive hill-climbing controller (0.123 and 0.150), while a shift-aware exact-posterior planner stays at 0.983 and 1.000. The learned model depends on the absolute intensity map. Inferring the gain at test time removes most of this loss without retraining (Section 5.7).

With darkness of 8, 16 and 32 steps, the function stays within 0.06–0.11 of the posterior-sampling planner (0.350, 0.472 and 0.493 against 0.410, 0.552 and 0.603).

## 5.7 Gain Inference Without Retraining

Inferring the gain at test time removes most of the collapse under a ±20% gain change, with no weight changed (**Table 5**). With the 21-gain bank, success at $d = 16$ rises from 0.002 to 0.858 at gain 0.8 (+0.857 [0.620, 1.093], $p_{Holm} = 0.016$) and from 0.042 to 0.758 at gain 1.2 (+0.717 [0.410, 1.024], $p_{Holm} = 0.029$). Both lie within 0.09 of the known-gain upper bound (differences 0.030 and 0.087, not significant). The 514-parameter function ($d = 8$) recovers as well, from 0.000 to 0.890 and from 0.068 to 0.812.

**Table 5.** Standard-task success under a test-time change of light gain, without retraining. Means of 3 seeds × 200 episodes; all rows of one model use the same episodes. The exact-posterior planner is given the true gain.

| Controller | Learned parameters | Gain 0.8 | Gain 1.0 | Gain 1.2 |
| --- | --- | --- | --- | --- |
| EOP d = 16, uncorrected | 1,378 | 0.002 | 0.873 | 0.042 |
| EOP d = 16 + online log-gain gradient | 1,378 | 0.630 | 0.692 | 0.253 |
| **EOP d = 16 + gain bank, 21 gains** | 1,378 | **0.858** | 0.772 | **0.758** |
| EOP d = 16 + gain bank, 41 gains (post hoc) | 1,378 | 0.837 | 0.763 | 0.710 |
| EOP d = 16 + known gain (upper bound) | 1,378 | 0.888 | 0.873 (= uncorrected) | 0.845 |
| EOP d = 8, uncorrected | 514 | 0.000 | 0.920 | 0.068 |
| **EOP d = 8 + gain bank, 21 gains** | 514 | **0.890** | 0.883 | **0.812** |
| Reactive hill-climbing controller | 0 | 0.123 | 0.135 | 0.150 |
| Posterior-sampling planner | 0 | 0.983 | 0.993 | 1.000 |

The bank finds the gain quickly once the agent plans. Its median estimate equals the grid value nearest the true gain (0.805 and 1.192) from step 10 on. By step 60, 90% of $d = 16$ episodes are within 5% of the true gain at both shifts.

The online gradient recovers less, and more slowly: +0.628 at gain 0.8 ($p_{Holm} = 0.049$) and +0.212 at gain 1.2 ($p_{Holm} = 0.060$). At step 10 its median estimate is still 0.917 for a true gain of 0.8 and 1.051 for 1.2; only 3% and 17% of episodes are then within 5%. A single filter can explain a scaled reading by moving its latent to another position, so the one-step prediction error that drives the gradient shrinks before the gain is corrected. The bank keeps each gain in its own filter and compares whole histories, so the action model can reject a gain whose predicted readings do not follow the actions. This reading is an interpretation, not a separate test.

Gain inference costs something when the gain has not changed. At gain 1.0 the bank lowers success from 0.873 to 0.772 at $d = 16$ (−0.102 [−0.149, −0.055], $p = 0.011$, $p_{Holm} = 0.068$) and from 0.920 to 0.883 at $d = 8$ (not significant); the online gradient lowers it to 0.692. Grid resolution is not the cause: the 41-gain grid, which contains $g = 1$, gives 0.763. Nor is the cost confined to misidentified episodes. Where the estimate was within 5% of 1 by step 10, success was 0.783, against 0.858 for the uncorrected function on the same episodes. The likely source is the first steps, when 76% of estimates are still more than 5% off at step 5 and the planner follows a changing hypothesis; this was not tested directly. The bank added about 6% to the run time of a planning run (123 s against 116 s with the known gain, on a shared CPU).

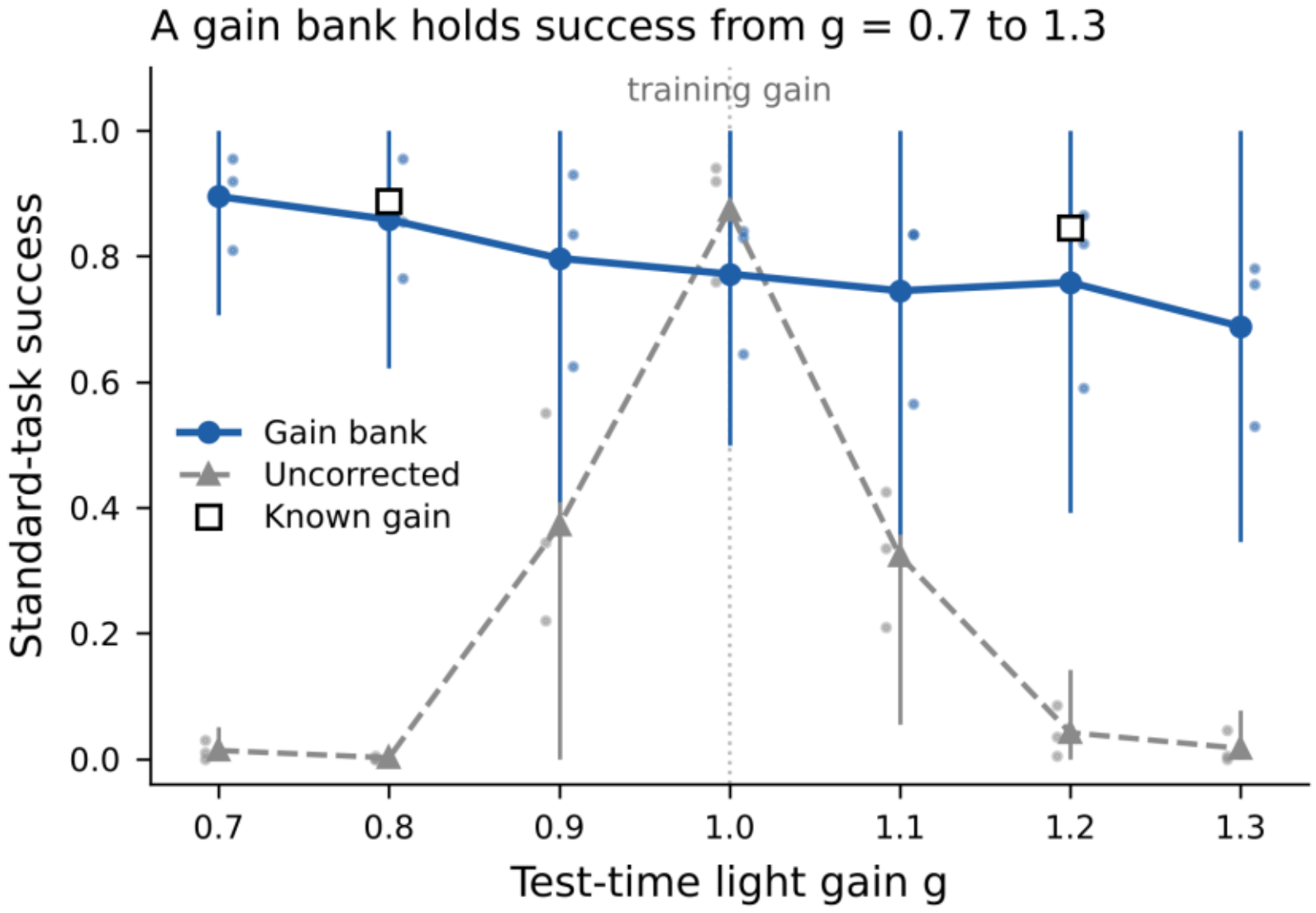

**Fig. 4.** Standard-task success against the test-time light gain, $d = 16$, without retraining. The uncorrected function holds its success only at the training gain and loses more than half of it at ±10%. The 21-gain bank keeps it over the whole range; its gain over the uncorrected function is +0.882 at gain 0.7, +0.425 at 0.9, +0.422 at 1.1 and +0.672 at 1.3 ($p_{Holm}$ = 0.007, 0.018, 0.10 and 0.025). Open squares: known-gain upper bound.

## 5.8 Control Comparisons

The same harness evaluated other compact predictive learners as controls: memoryless and recurrent observation predictors, and joint-embedding predictive models with and without transport-based transition matching. Across 25–1,017 parameters, none reached either viability threshold; the best mean success was 0.21 and the best 10-step MAE 0.18. Adding pointwise or Wasserstein displacement-matching losses to the function's own latent did not lower $M^*$; it moved it from 514 to 1,378 parameters. The positive result is therefore specific to the function's design, not to model size.

## 5.9 Discussion

Four properties explain why the function works in this setting.

1. **The target is the full density of the next reading.** Under aliasing that density is multimodal. The quadrature-normalised energy represents it; a point prediction or a single Gaussian does not (**Table 2**, GRU).
2. **The likelihood anchors the latent.** A state that ignores the light cannot lower the loss, so the function needs no variance floor and its latents always depend on the reading.
3. **The state update has the structure of a filter.** A prior from the action model is followed by a correction proportional to the prediction error. This yields a code from which the filtering posterior can be decoded; removing the correction removes all posterior information.
4. **Training is multi-step.** Open-loop likelihood over 10 steps keeps rollouts calibrated, which planning needs.

The second property also separates this function from recent work on collapse in joint-embedding world models. Variance-, rank- and supply-based safeguards, including the encoder constraint of SADL [29], measure how much a latent varies and how much of that variation reaches the endpoint. They do not ask whether the variation comes from the observation. In our control runs, all 32 joint-embedding configurations passed a variance floor, yet 14 of them were largely observation-blind (blindness $R^2$ above 0.5). We did not test SADL on these controls, so whether it would help them remains open. The blindness test is in any case the more direct check for a small world model.

The function's own failures at small size are not collapse either. At $d = 4$ its latent has a standard deviation of 0.667, an effective rank of 2.0–3.1 out of 4 and a blindness $R^2$ of −0.48 (3 seeds). The failure therefore reflects too little capacity for the 24-position posterior, which a collapse safeguard is not expected to supply.

These findings agree with the closest prior studies (Section 3.6). As in Hennig et al. [18], posterior-encoding codes appear only above a capacity threshold: here at $d = 8$. As in Lambrechts et al. [17], posterior information and control quality rise together. Unlike the free-energy agent of McGregor et al. [13], whose generative model was given and which iterated tens to hundreds of times per step, the function learns its model and needs one correction step.

The gain over an untrained control is also larger here than in the value-trained GRUs of Hennig et al. Their linear posterior readout rose from about 0.4 to 0.61–0.67; our softmax readouts rose from 0.180–0.285 to 0.879–0.914. The probes differ, so this comparison is indicative only. A plain linear regression onto the posterior vector reaches only 0.306 for our latent, which shows that the function encodes the posterior nonlinearly.

## 6. Conclusion

A minimal action-conditioned energy-based predictive function, given one scalar light reading per step, learns a latent state that encodes the exact filtering posterior well enough for multi-step prediction, counterfactual prediction and planning in an aliased world. Its smallest viable version has 514 parameters.

The answers to the four research questions are as follows.

- **RQ1, sufficiency.** At $d = 16$, the 10-step predictive KL to the Bayes density is 0.158 nats, against 0.587 or more for every baseline. A probe decodes the exact filtering posterior from the latent with $R^2 = 0.914$.
- **RQ2, utility.** Planning in the latent succeeds in 0.882 of episodes, against 0.135 for a reactive hill-climbing controller, and in 0.943 with longer training.
- **RQ3, minimality.** With $d = 8$ (514 parameters), every seed passes the pre-registered thresholds: success 0.920 and 10-step MAE 0.083.
- **RQ4, necessity and robustness.** A prediction-error correction (one step suffices), action conditioning and at least eight latent dimensions are each necessary. The function tolerates observation noise and actuator slip. A ±20% change of light gain collapses planning, but inferring the gain at test time with a bank of gain hypotheses restores success to 0.76–0.89 without retraining.

The design choices that make this possible are simple. The density of the next reading is modelled in full and normalised exactly. The likelihood anchors the latent without any anti-collapse term. The state is updated like a filter, by a learned prediction-error correction of an action-driven prior.

### 6.1 Limitations

- **One small world.** The evidence comes from a 24-position ring with one exploration

policy. In two harder worlds tested with the same function, a 2-D arena with an oriented sensor and a ring with a hidden switchable lamp, the latent captured less of the filtering posterior ($R^2$ 0.33 and 0.55 at $d = 16$).

- **The strictest criterion was not met.** No configuration reached a 10-step KL below 0.05 nats; the best was 0.073 ($d = 32$, 4,000 updates).
- **Gain dependence.** The weights are tied to the light intensity seen in training. Test-time gain inference recovers ±20% shifts, but it was tested only for a gain that is constant within an episode and lies inside its grid (0.6–1.6). It also lowers success by 0.10 at $d = 16$ when the gain has not changed.
- **The planner does not value information.** It maximises expected light and cannot plan to reduce its own uncertainty.
- **Few seeds.** With 3–5 seeds, intervals on planning success are wide.

### 6.2 Future Work

1. Remove the cost of gain inference at the training gain, for example with a prior that favours $g = 1$. Compare the gain bank with training over a range of gains, and with a gain-invariant code that predicts changes in the reading, as bacteria compare one signal over time.
2. Add information-seeking planning, such as sampling latent hypotheses or scoring expected information gain.
3. Test how the minimum viable size grows with the number of distinguishable posterior states, in larger and continuous worlds.
4. Run the function on a single-pixel robot, where 514 parameters fit easily on a microcontroller.

## Author contributions and use of artificial intelligence

The author formulated the research questions, directed the research, and prepared the manuscript. Anthropic’s Claude was used as a research assistant to explore algorithmic ideas, support the development of the energy-based predictive model, assist with experimental design and code development, review relevant literature, and refine the manuscript. The author takes full responsibility for the originality, accuracy, and scientific integrity of the work.

## Appendix

The simulation and training code, the test-time gain-inference controller, the trained models and the per-run results behind every table and figure are available from https://github.com/selcukyazarklu/minimal-predictive-ebm

## References

[1] L. P. Kaelbling, M. L. Littman, and A. R. Cassandra, “Planning and acting in partially observable stochastic domains,” *Artificial Intelligence*, vol. 101, no. 1–2, pp. 99–134, 1998. Article (CrossRef Link)

[2] S. Singh, M. James, and M. Rudary, “Predictive State Representations: A New Theory for Modeling Dynamical Systems,” in *Proc. of the Conf. on Uncertainty in Artificial Intelligence (UAI)*, 2004. Article (CrossRef Link)

[3] D. Hafner et al., “Learning Latent Dynamics for Planning from Pixels,” *arXiv preprint* arXiv:1811.04551, 2018. Article (CrossRef Link)

[4] M. Assran et al., “V-JEPA 2: Self-Supervised Video Models Enable Understanding, Prediction and Planning,” *arXiv preprint* arXiv:2506.09985, 2025. Article (CrossRef Link)

[5] J. E. Segall, S. M. Block, and H. C. Berg, “Temporal comparisons in bacterial chemotaxis,” *Proceedings of the National Academy of Sciences*, vol. 83, no. 23, pp. 8987–8991, 1986. Article (CrossRef Link)

[6] G. Jékely, “Evolution of phototaxis,” *Philosophical Transactions of the Royal Society B: Biological Sciences*, vol. 364, no. 1531, pp. 2795–2808, 2009. Article (CrossRef Link)

[7] S. D. Whitehead and D. H. Ballard, “Learning to Perceive and Act by Trial and Error,” *Machine Learning*, vol. 7, no. 1, pp. 45–83, 1991. Article (CrossRef Link)

[8] J. K. O'Regan and A. Noë, “A sensorimotor account of vision and visual consciousness,” *Behavioral and Brain Sciences*, vol. 24, no. 5, pp. 939–973, 2001. Article (CrossRef Link)

[9] Y. Song and D. P. Kingma, “How to Train Your Energy-Based Models,” *arXiv preprint* arXiv:2101.03288, 2021. Article (CrossRef Link)

[10] M. Baltieri and C. L. Buckley, “An active inference implementation of phototaxis,” in *Proc. of the 14th European Conf. on Artificial Life (ECAL 2017)*, 2017. Article (CrossRef Link)

[11] R. D. Beer, “The Dynamics of Active Categorical Perception in an Evolved Model Agent,” *Adaptive Behavior*, vol. 11, no. 4, pp. 209–243, 2003. Article (CrossRef Link)

[12] R. P. N. Rao and D. H. Ballard, “Predictive coding in the visual cortex: a functional interpretation of some extra-classical receptive-field effects,” *Nature Neuroscience*, vol. 2, no. 1, pp. 79–87, 1999. Article (CrossRef Link)

[13] S. McGregor, M. Baltieri, and C. L. Buckley, “A Minimal Active Inference Agent,” *arXiv preprint* arXiv:1503.04187, 2015. Article (CrossRef Link)

[14] C. R. Shalizi and J. P. Crutchfield, “Computational Mechanics: Pattern and Prediction, Structure and Simplicity,” *Journal of Statistical Physics*, vol. 104, no. 3–4, pp. 817–879, 2001. Article (CrossRef Link)

[15] J. Subramanian, A. Sinha, R. Seraj, and A. Mahajan, “Approximate information state for approximate planning and reinforcement learning in partially observed systems,” *arXiv preprint* arXiv:2010.08843, 2020. Article (CrossRef Link)

[16] T. Ni et al., “Bridging State and History Representations: Understanding Self-Predictive RL,” in *Proc. of the Int. Conf. on Learning Representations (ICLR)*, 2024. Article (CrossRef Link)

[17] G. Lambrechts, A. Bolland, and D. Ernst, “Recurrent networks, hidden states and beliefs in partially observable environments,” *Transactions on Machine Learning Research*, 2022. Article (CrossRef Link)

[18] J. A. Hennig, S. A. Romero Pinto, T. Yamaguchi, S. W. Linderman, N. Uchida, and S. J. Gershman, “Emergence of belief-like representations through reinforcement learning,” *PLOS Computational Biology*, vol. 19, no. 9, Art. no. e1011067, 2023. Article (CrossRef Link)

[19] V. Mikulik et al., “Meta-trained agents implement Bayes-optimal agents,” in *Advances in Neural Information Processing Systems (NeurIPS 2020)*, 2020. Article (CrossRef Link)

[20] P.-C. Kuo, H. Hou, W. Dabney, and E. Walker, “Predictive Coding Enhances Meta-RL To Achieve Interpretable Bayes-Optimal Belief Representation Under Partial Observability,” in *Advances in Neural Information Processing Systems*, vol. 38, pp. 31829–31860, 2025. Article (CrossRef Link)

[21] A. Shai, S. Marzen, L. Teixeira, A. Oldenziel, and P. Riechers, “Transformers Represent Belief State Geometry in their Residual Stream,” in *Advances in Neural Information Processing Systems*, vol. 37, pp. 75012–75034, 2024. Article (CrossRef Link)

[22] J. Hewitt and P. Liang, “Designing and Interpreting Probes with Control Tasks,” in *Proc. of the 2019 Conf. on Empirical Methods in Natural Language Processing and the 9th Int. Joint Conf. on Natural Language Processing (EMNLP-IJCNLP)*, pp. 2733–2743, 2019. Article (CrossRef Link)

[23] T. Ni, B. Eysenbach, and R. Salakhutdinov, “Recurrent Model-Free RL Can Be a Strong Baseline for Many POMDPs,” in *Proc. of the Int. Conf. on Machine Learning (ICML)*, 2022. Article (CrossRef Link)

[24] K. Cho et al., “Learning Phrase Representations using RNN Encoder–Decoder for Statistical Machine Translation,” in *Proc. of the 2014 Conf. on Empirical Methods in Natural Language Processing (EMNLP)*, pp. 1724–1734, 2014. Article (CrossRef Link)

[25] R. Rubinstein, “The Cross-Entropy Method for Combinatorial and Continuous Optimization,” *Methodology and Computing in Applied Probability*, vol. 1, no. 2, pp. 127–190, 1999. Article (CrossRef Link)

[26] M. Assran et al., “Self-Supervised Learning from Images with a Joint-Embedding Predictive Architecture,” in *Proc. of IEEE/CVF Conf. on Computer Vision and Pattern Recognition (CVPR)*, pp. 15619–15629, 2023. Article (CrossRef Link)

[27] Y. Du, T. Lin, and I. Mordatch, “Model Based Planning with Energy Based Models,” in *Proc. of the Conf. on Robot Learning (CoRL)*, 2019. Article (CrossRef Link)

[28] F. K. Gustafsson, M. Danelljan, G. Bhat, and T. B. Schön, “Energy-Based Models for Deep Probabilistic Regression,” in *Computer Vision – ECCV 2020, Lecture Notes in Computer Science*, pp. 325–343, 2020. Article (CrossRef Link)

[29] J. Sun et al., “SADL: On the Demand-Supply Geometry of Representation Collapse,” *arXiv preprint* arXiv:2611.21596, 2026. Article (CrossRef Link)

[30] K. Friston, “The free-energy principle: a unified brain theory?,” *Nature Reviews Neuroscience*, vol. 11, no. 2, pp. 127–138, 2010. Article (CrossRef Link)

[31] J. Marino, Y. Yue, and S. Mandt, “Iterative Amortized Inference,” in *Proc. of the Int. Conf. on Machine Learning (ICML)*, 2018. Article (CrossRef Link)

[32] J. Tani, “Model-based learning for mobile robot navigation from the dynamical systems perspective,” *IEEE Transactions on Systems, Man, and Cybernetics, Part B (Cybernetics)*, vol. 26, no. 3, pp. 421–436, 1996. Article (CrossRef Link)

[33] T. Matsumoto and J. Tani, “Goal-Directed Planning for Habituated Agents by Active Inference Using a Variational Recurrent Neural Network,” *Entropy*, vol. 22, no. 5, Art. no. 564, 2020. Article (CrossRef Link)

[34] R. S. Sutton and B. Tanner, “Temporal-Difference Networks,” in *Advances in Neural Information Processing Systems 17 (NIPS 2004)*, 2004. Article (CrossRef Link)

[35] A. Atanov, J. Fu, R. Singh, I. Yu, A. Spielberg, and A. Zamir, “How Far Can a 1-Pixel Camera Go? Solving Vision Tasks Using Photoreceptors and Computationally Designed Visual Morphology,” in *Computer Vision – ECCV 2024, Lecture Notes in Computer Science*, pp. 458–476, 2024. Article (CrossRef Link)

[36] C. Pinneri et al., “Sample-efficient Cross-Entropy Method for Real-time Planning,” *arXiv preprint* arXiv:2008.06389, 2020. Article (CrossRef Link)